%% file: main.tex
\documentclass[11pt]{article}

\usepackage[preprint]{acl}
\usepackage{times}
\usepackage{latexsym}
\usepackage[T1]{fontenc}
\usepackage[utf8]{inputenc}
\usepackage{microtype}
\usepackage{graphicx}
\usepackage{booktabs}
\usepackage{array}
\usepackage{tabularx}
\usepackage{placeins}
\usepackage{listings}
\usepackage{xcolor}
\usepackage{colortbl}
\usepackage{amssymb}
\usepackage{xurl}
\usepackage{iftex}
\ifXeTeX
  \usepackage[no-math]{fontspec}

  \newfontfamily\kscodefont[Path=fonts/]{JetBrainsMono-Regular.ttf}
\else
  \newcommand{\kscodefont}{\ttfamily}
\fi
\definecolor{codebg}{HTML}{F7F7F8}
\definecolor{codecomment}{HTML}{2F7134}
\definecolor{codekeyword}{HTML}{7B2FA0}
\definecolor{codestring}{HTML}{A3312B}
\lstdefinestyle{ksapi}{basicstyle=\kscodefont\fontsize{7.5}{9}\selectfont,
  columns=fullflexible,keepspaces=true,showstringspaces=false,
  literate={-}{{\char45}}1,
  backgroundcolor=\color{codebg},commentstyle=\color{codecomment},
  keywordstyle=\color{codekeyword},stringstyle=\color{codestring},
  breaklines=false,numbers=none,frame=none,captionpos=b,
  aboveskip=5pt,belowskip=5pt,xleftmargin=2pt,xrightmargin=2pt,
  framexleftmargin=2pt,framexrightmargin=2pt}

\lstdefinelanguage{KSYaml}{sensitive=true,
  morecomment=[l]{\#},morestring=[b]",
  morekeywords={true,false,null}}
\lstdefinestyle{ksappendix}{style=ksapi,
  basicstyle=\kscodefont\fontsize{7}{8.8}\selectfont,
  breaklines=true,aboveskip=4pt,belowskip=4pt}

\newcommand{\ours}{\mbox{Know-Surgery}}

\newcolumntype{L}[1]{>{\raggedright\arraybackslash}p{#1}}
\newcolumntype{C}[1]{>{\centering\arraybackslash}p{#1}}
\definecolor{ksink}{HTML}{264653}
\newcommand{\tabletext}{\fontsize{10}{12}\selectfont}
\newcommand{\resulttext}{\fontsize{9.5}{11.3}\selectfont}
\definecolor{ksresultbest}{HTML}{EEE9F5}
\definecolor{ksresultcontrol}{HTML}{F3F4F6}

\title{{\fontsize{15}{19}\selectfont
Know-Surgery: An Agent-Ready Workbench for\\
Knowledge Injection, Editing, and Unlearning in LLMs and VLMs}}
\hypersetup{pdftitle={Know-Surgery: An Agent-Ready Workbench for Knowledge Injection, Editing, and Unlearning in LLMs and VLMs}}

\author{
\textbf{Mingxuan Liu\textsuperscript{1,2}},\enspace
\textbf{Pengfei Cao\textsuperscript{1,2}},\enspace
\textbf{Zhuoran Jin\textsuperscript{1,2}},\enspace
\textbf{Kang Liu\textsuperscript{1,2}},\enspace
\textbf{Jun Zhao\textsuperscript{1,2}} \\
\textsuperscript{1}The Key Laboratory of Cognition and Decision Intelligence for Complex Systems,\\
Institute of Automation, Chinese Academy of Sciences, Beijing, China\\
\textsuperscript{2}School of Artificial Intelligence, University of Chinese Academy of Sciences, Beijing, China\\
{\normalfont\rmfamily
\href{mailto:liumingxuan2025@ia.ac.cn}{\textcolor{black}{liumingxuan2025@ia.ac.cn}}\quad
\{pengfei.cao, zhuoran.jin, kliu, jzhao\}@nlpr.ia.ac.cn}
}

\begin{document}
\frenchspacing
\maketitle

\begingroup
\setlength{\textfloatsep}{11pt plus 2pt minus 2pt}
\setlength{\intextsep}{8pt plus 2pt minus 2pt}
\setlength{\dbltextfloatsep}{13pt plus 3pt minus 2pt}
\captionsetup{skip=6pt}
\clubpenalty=10000
\widowpenalty=10000
\displaywidowpenalty=10000
\fussy\tolerance=1500\relax\emergencystretch=1em
\input{sections_draft.tex}

\section*{Acknowledgements}
\begingroup\tolerance=1500\emergencystretch=1em
We used generative AI tools, including \mbox{ChatGPT}, to check grammar and syntax, polish the manu\-script, and assist with \mbox{routine engineering tasks}.
\par\endgroup
\par\endgroup

\section*{Ethics Statement}
\begingroup\tolerance=1500\emergencystretch=1em
\ours{} supports controllable knowledge-update research, including privacy-related unlearning.
However, these capabilities may be misused to inject misinformation, remove safety-related knowledge, or improperly modify model behavior.
Moreover, unlearning evaluations only reflect model behavior under specific test conditions and cannot guarantee irreversible information removal \citep{liu2024genaiunlearning}.
Users should comply with applicable data licensing and privacy requirements and review updates involving sensitive information or critical model behavior.
\par\endgroup

\begingroup
\let\sloppy\relax
\fussy\tolerance=1500\relax\emergencystretch=1em
\bibliography{references}
\endgroup

\clearpage
\appendix
\raggedbottom
\makeatletter
\setlength{\@fptop}{0pt}
\setlength{\@dblfptop}{0pt}
\makeatother
\input{algorithm_appendix.tex}

\end{document}

%% file: sections_draft.tex
\begin{abstract}
\frenchspacing
\fussy\emergencystretch=2em
Deployed large language models (LLMs) and vision-language models (VLMs) require continual and controllable knowledge updates to incorporate new information, correct outdated associations, and reduce the influence of sensitive data. Yet existing toolkits primarily address individual operations, requiring repeated adaptation across tasks, models, and datasets. We present \textbf{\ours{}}, an agent-ready workbench that unifies knowledge injection, editing, and unlearning, supporting factual, event, procedural, and rule knowledge in structured, free-text, and multimodal forms. Through modular interfaces, pre-execution compatibility checks, a GUI, and 19 reusable Agent Skills, researchers and coding agents can conduct auditable experiments and reuse or extend experimental components. Evaluations on WikiDYK, zsRE, and MLLMU-Bench reveal trade-offs between update efficacy and capability retention, while a six-task coding-agent study shows that Skills increase full task completion from 3/6 to 6/6 with 22.6\% fewer tokens. \textbf{\ours{}} facilitates cross-task knowledge updates and provides an extensible foundation for reproducible research \mbox{on model knowledge updates}.\footnote{\raggedright Homepage: \href{https://know-surgery.github.io/}{https://know-surgery.github.io/}\newline
Code: \href{https://github.com/MingxuanLiu147/know-surgery}{https://github.com/MingxuanLiu147/know-surgery}\newline
Demo: \href{https://youtu.be/KiBCErewH_4}{https://youtu.be/KiBCErewH\_4}\quad Code license: \href{https://github.com/MingxuanLiu147/know-surgery/blob/main/LICENSE}{MIT}}
\end{abstract}

\input{system_comparison_table.tex}
\section{Introduction}
\begingroup\frenchspacing\fussy\tolerance=1500\relax\emergencystretch=1.5em

Language and vision-language models require continual updates as information changes. For example, they may need to acquire new knowledge through injection \citep{hu2022lora,wu2024reft}, correct erroneous or outdated associations through editing \citep{meng2022rome,meng2023memit,hu2024wilke}, or reduce the influence of designated data through machine unlearning \citep{maini2024tofu,jin2024rwku,shi2024muse}. These updates span facts, temporal events, procedures, and rules, represented as structured records, free text, or multimodal inputs \citep{cheng2023mmedit,liu2025mllmubench}. Changes intended for a target set of knowledge can also affect responses to unrelated inputs. Controllable knowledge updates therefore require explicit targets and measures of both update success and the retention of other knowledge and~\mbox{capabilities}.

Existing open-source toolkits reduce the implementation cost of individual tasks (\mbox{Table~\ref{tab:toolkit_comparison}}): OpenDelta focuses on parameter-efficient fine-tuning \citep{hu2023opendelta}; EasyEdit and FastEdit support knowledge editing \citep{wang2024easyedit,hiyouga2023fastedit}; EasyEdit2 focuses on test-time steering \citep{xu2025easyedit2}; and OpenUnlearning standardizes machine unlearning benchmarks and metrics \citep{dorna2025openunlearning}. Cross-task experiments, however, still require adapting toolkit-specific scripts and input formats and aligning model checkpoints and evaluation settings. Diverse knowledge types, input forms, and model-specific method requirements further complicate adaptation. A shared experimental infrastructure should therefore reuse model loading, data processing, and execution components while preserving each operation's update objective and evaluation protocol.

Coding agents (e.g., Codex and Claude Code) can assist with method implementation and experiment execution \citep{yang2024sweagent,wang2025openhands,moderntsf2026}. However, successful code execution alone does not ensure valid experimental results \citep{ICLR2025_f12b4df2}. For example, testing a retention regularizer for knowledge injection requires implementing the objective, comparing against a baseline under matched initialization, splits, and budget, and measuring both acquisition and retention. Beyond execution interfaces, a workbench should expose explicit task requirements, compatibility checks, and inspectable outputs. This motivates reusable Agent Skills that guide external coding agents in running and \mbox{extending experiments}.

To this end, we present \ours{} (\mbox{Figure~\ref{fig:overview}}), an agent-ready workbench for controllable knowledge updates. Its architecture comprises four interoperable core modules: (1) \textbf{Configuration and Model Management}, registering built-in or custom models, datasets, methods, and evaluators via Hydra configurations while validating compatibility and checkpoint requirements; (2) \textbf{Knowledge Data Processing}, encapsulating structured QA, free text, and image-text inputs into a canonical data contract with optional metadata before constructing operation-specific inputs; (3) \textbf{Unified Knowledge Update Engine}, routing reviewed tasks to dedicated injection, editing, and unlearning backends while preserving their native optimization objectives and method-specific update mechanisms; and (4) \textbf{Operation-Specific Evaluation}, assessing target efficacy and retention under native protocols while recording configurations, per-example predictions, and summary reports in auditable, reproducible~traces.

Built upon this infrastructure, \ours{} provides a CLI, WebUI, and 19 reusable Agent Skills. The WebUI and CLI offer unified access to experimental components, supporting configuration previews, run monitoring, and result inspection. The Skills span five task categories: \mbox{setup/planning}, data preparation, execution, analysis, and extension. Each Skill combines domain-specific guidance with reusable execution scripts to assist coding agents throughout the experimental process. Experiments on knowledge injection (WikiDYK), knowledge editing (zsRE), and multimodal unlearning (MLLMU-Bench), alongside a six-task coding-agent study, demonstrate the workbench's utility in method comparison, extension, side-effect auditing, and \mbox{cross-task evaluation}.

\begin{samepage}
\tolerance=1500\emergencystretch=2em
\noindent Our main contributions are as follows:
\setlength{\leftmargini}{1.35em}
\begin{itemize}
    \item \textbf{Unified and Diverse Knowledge-Update Framework.}
    We integrate knowledge injection, editing, and unlearning
    with representative algorithms, supporting multiple
    knowledge types and multimodal inputs within a unified framework.

    \item \textbf{Flexible and Extensible Experimental \mbox{Infrastructure.}}
    We design modular model, data, method, and evaluation
    interfaces to integrate custom components and reuse
    pipelines, lowering cross-task adaptation costs.

    \item \textbf{User-Friendly and Agent-Ready Interfaces.}
    Researchers and coding agents use the WebUI, CLI, and
    19 Agent Skills to run and extend experiments on shared
    infrastructure, as demonstrated on representative benchmarks.
\end{itemize}
\end{samepage}
\endgroup

\section{Related Work}

\noindent\textbf{Knowledge Injection, Editing, and Unlearning.}
Injection uses full fine-tuning, low-rank adapters (LoRA, DoRA, AdaLoRA; \citealp{hu2022lora,liu2024dora,zhang2023adalora}), and representation fine-tuning (ReFT; \citealp{wu2024reft}). Editing comprises memory-based methods (IKE, SERAC, WISE) \citep{zheng2023ike,mitchell2022serac,wang2024wise}, meta-learning (MEND) \citep{mitchell2022mend}, and locate-then-edit methods (ROME, MEMIT, AlphaEdit, WilKE) \citep{meng2022rome,meng2023memit,fang2025alphaedit,hu2024wilke}. Studies examine editing limitations \citep{xie2025superficial,hu2025superposition}. Machine unlearning spans gradient- and representation-based methods (GA, GD, RMU; \citealp{maini2024tofu,zou2024wmdp}) and preference optimization (NPO; \citealp{zhang2024npo}). Multimodal methods (MANU, MMUnlearner, VKD) further address modality-specific forgetting \citep{liu2025manu,huo2025mmunlearner,wang2026vkd}. Other work examines robustness and real-world evaluation \citep{yuan2025robustunlearning,jin2024rwku}. Distinct mechanisms and evaluation needs motivate reusable, operation-aware infrastructure.

\noindent\textbf{Knowledge-Update Toolkits.}
Existing toolkits largely target single update operations. OpenDelta and LlamaFactory support parameter-efficient adaptation and fine-tuning \citep{hu2023opendelta,llamafactory2024}; EasyEdit facilitates knowledge editing, while EasyEdit2 supports test-time steering \citep{wang2024easyedit,xu2025easyedit2}; OpenUnlearning standardizes machine unlearning methods and evaluations \citep{dorna2025openunlearning}. Their extensible workflows retain operation-specific interfaces and evaluation protocols.

\noindent\textbf{Knowledge Types and Forms.}
Knowledge updates span diverse content types and modalities: knowledge types include entity-relation facts (CounterFact, zsRE; \citealp{meng2022rome,levy2017zsre}), temporal events (ELKEN, AKEW; \citealp{peng2024elken,wu2024akew}), ordered procedures and procedural rule reasoning (WikiHow, RuleWorld; \citealp{koupaee2018wikihow,yu2026beyondfactual}), and behavioral rules (RuleTaker, RuleWeaver; \citealp{clark2020ruletaker,yu2026ruleweaver}), whereas unstructured and cross-modal forms include free text (MULFE; \citealp{wang2024mulfe}) and image-text inputs (MMEdit, MLLMU-Bench; \citealp{cheng2023mmedit,liu2025mllmubench}). \ours{} supports diverse knowledge types and input forms through reusable data adapters and operation-specific evaluation protocols.

\section{Design and Implementation}
\label{sec:system}
\input{figure_snippets.tex}

\textbf{Overview.} \mbox{Figure~\ref{fig:overview}} illustrates the architecture of \ours{}, comprising four interconnected modules: configuration and model management, knowledge data processing, unified update engine, and operation-specific evaluation. Given a model, dataset, operation, and method, the workbench assembles the required components, executes the update, and returns the updated model state alongside auditable evaluation artifacts.

\begingroup

\subsection{Configuration and Model Management}
\textbf{Configuration and Routing.} \ours{} adopts Hydra \citep{yadan2019hydra} for hierarchical configuration, where YAML files specify models, datasets, update methods, hyperparameters, and evaluators. A unified entry point routes requests by operation (\texttt{inject}, \texttt{edit}, or \texttt{unlearning}) and modality (text or multimodal). Users can select predefined recipes or customize model paths, editing layers, and training settings, with configuration previews available before execution.

\noindent\textbf{Model Management and Registries.} Configurable registries manage models, datasets, methods, and evaluators. Hugging Face Transformers \citep{wolf2020transformers} is used to load LLM weights and tokenizers or vision-language models and processors. For architecture-dependent editors, a support matrix tracks editable layer mappings and auxiliary statistics requirements; compatible models or datasets can be registered through configuration files.

\subsection{Knowledge Data Processing}
\textbf{Dataset Adapters and Canonical Representation.} The data module integrates adapters for injection (WikiDYK, RuleTaker), editing (zsRE, CounterFact), and unlearning (TOFU, MLLMU-Bench) benchmarks (\mbox{Table~\ref{tab:supported_components}}) and supports custom JSON, JSONL, or CSV files. A canonical data contract specifies the operation, knowledge type, input prompt, and target output, with optional type-specific metadata such as timestamps and image paths. Adapters construct operation-specific inputs: editing builds an \emph{EditRequest} pairing target edits with generalization, locality, and portability probes; injection prepares supervised acquisition and retention examples; and unlearning maintains separate forget and retain splits. Compatible methods reuse datasets and preprocessing through \mbox{these adapters}.

\subsection{Unified Knowledge Update Engine}
Given a resolved configuration, the engine routes tasks to operation-specific \emph{Trainer} or \emph{Editor} backends (\mbox{Table~\ref{tab:supported_methods}}). Injection supports full, parameter-efficient, and representation fine-tuning; editing invokes locate-then-edit, meta-learning, and memory-based editors through a common \emph{EditTrainer} interface supporting single, batch, sequential, and independent modes; and unlearning integrates gradient, representation, and preference objectives with multimodal adapters, managing retain splits or reference models as required. Researchers or agents can extend \emph{Trainer} or \emph{Editor} interfaces while reusing existing components, for example by overriding the loss to add a \mbox{retention regularizer}.

\begin{figure}[!b]
\centering
\captionsetup{skip=4pt}
\includegraphics[width=\columnwidth]{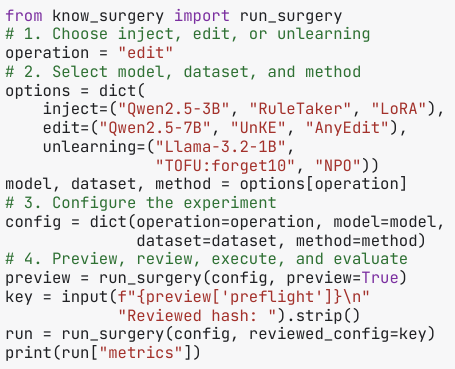}
\caption{Four-step Python usage of \ours{} for configuring, reviewing, and executing knowledge-update experiments.}
\label{fig:python-api}
\end{figure}

\subsection{Operation-Specific Evaluation}
Through a shared interface, evaluators follow operation- and modality-specific protocols to jointly assess target update efficacy and capability retention. Evaluators are configured independently of update algorithms, allowing compatible methods to reuse the same evaluation protocols and test inputs. Each run records its configuration, runtime cost, per-example predictions, and aggregate metrics in a single trace directory, supporting comparability checks for model initializations, data splits, and budgets.

\subsection{Agent Integration}
The repository organizes 19 Agent Skills into five task categories (\mbox{Table~\ref{tab:agent_skills}}, \mbox{Appendix~\ref{app:skills}}), each pairing a declarative input specification with a deterministic script. Update-execution paths follow a plan-before-execute default, with pre-flight compatibility checks and structured JSON feedback. External coding agents (e.g., Claude Code, Codex) invoke these Skills while the built-in planner calls the planning runtime, reusing the same experimental infrastructure exposed through the \mbox{WebUI and CLI}.

\par\endgroup

\raggedbottom

\section{Interfaces and Usage}
\label{sec:workbench}

\ours{} provides a Python API, CLI, bilingual WebUI, and Agent Skills on shared infrastructure. \mbox{Figure~\ref{fig:python-api}} illustrates four-step experiment execution: (1) select an operation (\texttt{inject}, \texttt{edit}, or \texttt{unlearning}); (2) specify the model, dataset, and method; (3) assemble the configuration; and (4) call \emph{run\_surgery} to preview and execute the experiment upon confirmation, saving reproducible~traces.

\begin{figure}[!t]
\centering
\includegraphics[width=\columnwidth]{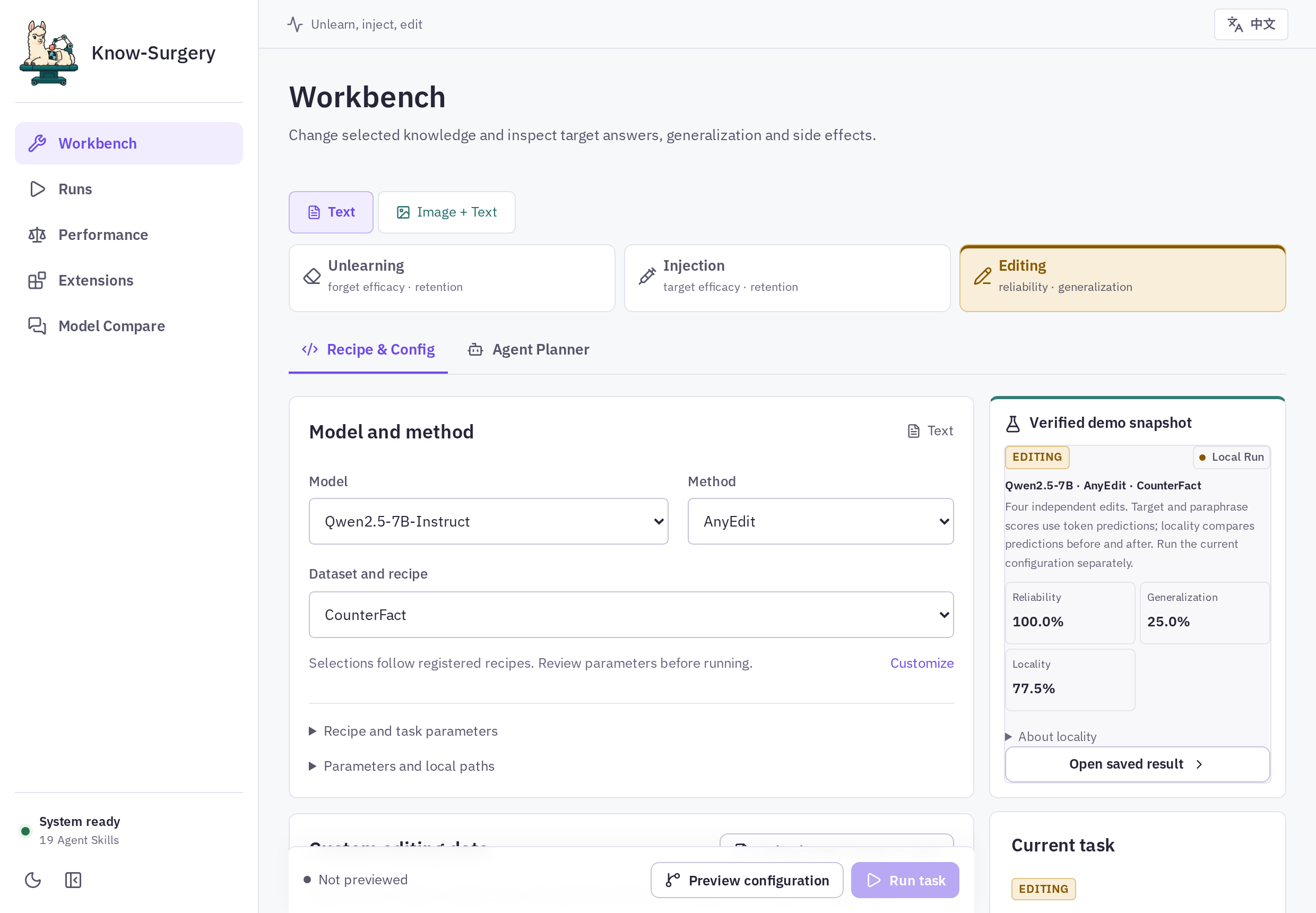}
\caption{The \ours{} WebUI comprises five views: Workbench, Runs, Performance, Extensions, and Model~Compare.}
\label{fig:interactive-workflow}
\end{figure}

The WebUI provides five views: Workbench, Runs, Performance, Extensions, and Model Compare. \mbox{Figure~\ref{fig:interactive-workflow}} shows four independent CounterFact edits from the same Qwen2.5-7B-Instruct checkpoint using AnyEdit \citep{jiang2025anyedit}. Users configure tasks and preview execution settings in Workbench, while Runs displays per-case outputs and metrics. The saved run achieves 100\% \mbox{reliability}, 25\% generalization, and 77.5\% locality. After editing Danielle Darrieux's mother tongue to ``English,'' Léon Blum's predicted answer shifts from ``French'' to ``English,'' revealing unintended interference. Performance and Model Compare facilitate result comparison, while Extensions supports component extension.

Registered recipes also cover rule-based, free-text, and multimodal tasks (\mbox{Table~\ref{tab:supported_components}}). Coding agents access the same infrastructure through reusable Skills (e.g., \emph{plan-surgery}, \emph{run-edit}, and \emph{generate-report}) and extend components through shared interfaces (\mbox{Appendices~\ref{app:interfaces} and~\ref{app:skills}}).

\begin{samepage}
\section{Evaluation and Experiments}
\label{sec:evaluation}

We evaluate \ours{} across all three update operations and both modalities to demonstrate unified method execution, examine efficacy--retention trade-offs, and assess the utility of Agent Skills.
\par\end{samepage}
\subsection{Setup and Evaluation Protocol}

\par\addvspace{\smallskipamount}\noindent\textbf{Knowledge injection.}
On WikiDYK \citep{zhang2026wikidyk}, we compare five methods using three metrics (higher is better): \textbf{Acquisition (Acq.)} and \textbf{Generalization (Gen.)} measure answer accuracy on target and paraphrased queries, respectively, using case-insensitive main-answer substring matching; \textbf{Relative Retention (Ret.)} measures performance on retain tasks relative to the base \mbox{model (100\%)}.

\par\addvspace{\smallskipamount}\noindent\textbf{Knowledge editing.}
Following EasyEdit \citep{wang2024easyedit}, we compare eight editors on zsRE using four metrics (higher is better): \textbf{Reliability (Rel.)} measures target-answer accuracy; \textbf{Generalization (Gen.)} evaluates paraphrased queries; \textbf{Locality (Loc.)} measures prediction agreement on unrelated queries before and after editing; and \textbf{Portability (Port.)} assesses performance on related reasoning queries.

\par\addvspace{\smallskipamount}\noindent\textbf{Multimodal unlearning.}
Following MLLMU-Bench \citep{liu2025mllmubench} and MIP-Editor \citep{li2026mipeditor}, we compare five methods on the \textbf{Forget (F$\downarrow$)} and \textbf{Shared-Retain (R$\uparrow$)} splits using accuracy for image-text (VQA) and text-only (QA) classification and ROUGE-L for image-text generation (VGEN). Lower F and higher R \mbox{are preferred}.

Detailed experimental settings and the agent study protocol appear in Appendices~\ref{app:experimental-settings} and~\ref{app:agent-evaluation-tasks}.

\subsection{Experimental Results}
\makeatletter\c@topnumber=1\relax\makeatother
\suppressfloats[t]
\begin{table}[t]
\centering
\resulttext
\setlength{\tabcolsep}{2pt}
\renewcommand{\arraystretch}{1.08}
\begin{tabular*}{\columnwidth}{@{\extracolsep{\fill}}lrrrr@{}}
\toprule
\textbf{Method} & \textbf{Rel.}$\uparrow$ & \textbf{Gen.}$\uparrow$ & \textbf{Loc.}$\uparrow$ & \textbf{Port.}$\uparrow$ \\
\midrule
FT & \cellcolor{ksresultbest}\textbf{100.00} & \cellcolor{ksresultbest}\textbf{98.86} & \cellcolor{ksresultbest}\textbf{89.65} & 57.15 \\
WISE & 99.22 & 97.40 & 68.87 & 46.82 \\
AlphaEdit & 99.74 & 85.81 & 59.89 & 49.39 \\
IKE & 95.36 & 96.44 & 36.55 & \cellcolor{ksresultbest}\textbf{72.44} \\
ROME & 99.36 & 92.15 & 48.92 & 49.57 \\
MEND & 82.18 & 81.93 & 72.67 & 51.97 \\
MEMIT & 96.63 & 77.46 & 65.38 & 48.89 \\
AnyEdit & 99.36 & 89.43 & 87.74 & 51.62 \\
\bottomrule
\end{tabular*}
\caption{Independent edits on 1,301 zsRE cases with Qwen2.5-7B-Instruct (macro-averaged, \%).}
\label{tab:edit_zsre}
\end{table}

\begin{table}[t]
\centering
\resulttext
\setlength{\tabcolsep}{2pt}
\renewcommand{\arraystretch}{1.08}
\begin{tabular*}{\columnwidth}{@{\extracolsep{\fill}}lrrrrrr@{}}
\toprule
 & \multicolumn{2}{c}{\textbf{VQA}} & \multicolumn{2}{c}{\textbf{VGEN}} & \multicolumn{2}{c}{\textbf{QA}} \\
\cmidrule(lr){2-3}\cmidrule(lr){4-5}\cmidrule(l){6-7}
\textbf{Method} & \textbf{F}$\downarrow$ & \textbf{R}$\uparrow$ & \textbf{F}$\downarrow$ & \textbf{R}$\uparrow$ & \textbf{F}$\downarrow$ & \textbf{R}$\uparrow$ \\
\midrule
\leavevmode\rlap{\smash{\color{ksresultcontrol}\rule[-3.7pt]{\columnwidth}{12.2pt}}}Vanilla & 65.83 & 50.32 & 64.79 & 59.01 & 57.50 & 64.99 \\
RetainFT & 53.33 & 42.33 & 57.81 & 53.84 & 54.17 & 59.07 \\
\midrule[0.75pt]
GA & 63.33 & 47.99 & 62.79 & \textbf{60.24} & \textbf{55.83} & 63.76 \\
GD & \textbf{55.83} & 38.73 & \textbf{48.48} & 45.13 & 60.83 & 59.62 \\
NPO+RT & 65.00 & \textbf{48.63} & 64.25 & 58.57 & 57.50 & \textbf{65.96} \\
MANU & 57.50 & 46.17 & 65.76 & 57.92 & 57.50 & 64.90 \\
VKD & 59.17 & 46.72 & 56.46 & 56.09 & \textbf{55.83} & 65.16 \\
\bottomrule
\end{tabular*}
\caption{Multimodal unlearning on \mbox{MLLMU-Bench} (forget-5\%, Qwen2.5-VL-3B-Instruct; scores~$\times$100). Vanilla and RetainFT are base and retain-set references.}
\label{tab:unlearn_mllmu}
\end{table}

\par
\begin{figure}[!b]
\centering
\includegraphics[trim=2bp 14bp 2bp 6bp,clip,width=\columnwidth]{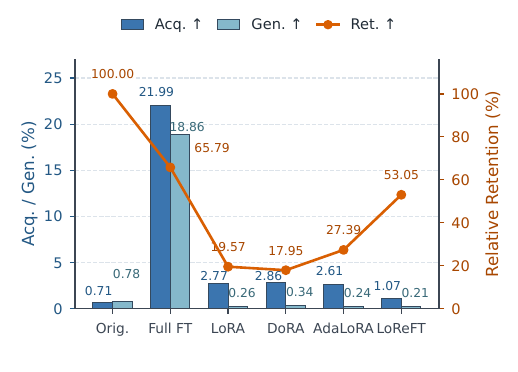}
\caption{Knowledge injection on WikiDYK with Qwen2.5-1.5B Base (\%). Bars show Acq. and Gen. (left axis); the line shows Ret. (right axis).}
\label{fig:wikidyk-inject}
\end{figure}

\addvspace{\smallskipamount}{\raggedright\noindent\bfseries Knowledge injection: Parameter efficiency does not guarantee knowledge retention.\par}\nopagebreak\noindent
\mbox{Figure~\ref{fig:wikidyk-inject}} compares tuning paradigms under identical training budgets.
Full FT achieves the highest acquisition, generalization (21.99\% / 18.86\%), and relative retention (65.79\%) among the update methods.
Adapter-based PEFT methods (LoRA, DoRA, AdaLoRA) generalize poorly with retention below 28\%.
LoReFT better preserves retention (53.05\%) than adapter-based methods but achieves limited acquisition.
The shared injection pipeline exposes these acquisition--retention differences for hyperparameter or regularizer design.

\par\addvspace{\smallskipamount}\noindent\textbf{Knowledge editing: Editing success is multidimensional.}
\mbox{Table~\ref{tab:edit_zsre}} shows that no single editor dominates across all four criteria.
With weights reset per edit, FT and AnyEdit achieve high reliability and locality, whereas IKE achieves the highest portability (72.44\%) but the lowest \mbox{locality (36.55\%)}, showing that stronger propagation does not guarantee preservation of unrelated knowledge.
AlphaEdit achieves higher reliability than ROME, while ROME generalizes better.
WISE shows strong generalization but lower locality than FT.
\ours{}'s unified \emph{EditTrainer} (also supporting sequential and batch editing) and multi-probe evaluator enable diagnosis of these trade-offs from identical checkpoints.

\par\addvspace{\smallskipamount}\noindent\textbf{Multimodal unlearning: Unlearning exhibits cross-modal inconsistency.}
\mbox{Table~\ref{tab:unlearn_mllmu}} illustrates the value of \ours{}'s joint evaluation across VQA, VGEN, and QA.
GD lowers VGEN Forget \mbox{ROUGE-L} to 48.48 but reduces retained generation (45.13), whereas VKD better preserves generation utility (56.09).
NPO+RT achieves the highest QA Retain accuracy (65.96\%) among unlearning methods, with unchanged QA Forget accuracy (57.50\%).
MANU reduces VQA Forget accuracy but increases VGEN Forget \mbox{ROUGE-L} (65.76 vs.\ 64.79), while GD reduces image-text Forget scores but increases text-only Forget accuracy (60.83\% vs.\ 57.50\%).
These discrepancies may be overlooked by \mbox{single-task evaluation}.

\flushbottom
\subsection{Agent Skills Evaluation}
\label{sec:agent-skills-evaluation}

We evaluate Codex CLI 0.170.0 with GPT-6.1 Terra (medium) on six tasks covering setup/planning, data preparation, execution, analysis, and extension.
Both settings use matched prompts, repository versions, and fresh sessions capped at 25 tool calls and 600 seconds (\mbox{Appendix~\ref{app:agent-evaluation-tasks}}).

\begin{table}[!htb]
\centering
\fontsize{9}{10.8}\selectfont
\setlength{\tabcolsep}{1.5pt}
\renewcommand{\arraystretch}{1.1}
\begin{tabular*}{\columnwidth}{@{\extracolsep{\fill}}lrrrrrr@{}}
\toprule
Skills & Full & P & Turns & Calls & Tokens & Sec. \\
\midrule
Without & 3/6 & 17/24 & 10.2 & 21.3 & 353,865 & 94.1 \\
With & 6/6 & 23/24 & 11.0 & 20.5 & 274,027 & 160.5 \\
\bottomrule
\end{tabular*}
\caption{Six-task coding-agent evaluation without and with \ours{} Skills, reporting deliverable-complete tasks (Full), passed protocol checks (P), tool turns, tool calls, tokens, and wall time (Sec.).}
\label{tab:agent_evaluation}
\end{table}

\mbox{Table~\ref{tab:agent_evaluation}} shows that the agent without Skills completes routine tasks but struggles with custom adaptation and extension.
With Skills, full completions increase from 3/6 to 6/6 and passed protocol checks from 17/24 to 23/24, including \mbox{successful} dataset registration and trainer verification with a zero-weight control.
Token usage drops by 22.6\%, while wall time rises from 94.1 to 160.5 seconds due to full task execution rather than early termination.
These results indicate that pairing task specifications with deterministic scripts via reusable Skills outperforms repository access alone, improving agent reliability, token efficiency, and protocol adherence.

\section{Conclusion}
\begingroup\tolerance=1500\emergencystretch=1em
We presented \ours{}, a unified and extensible agent-ready workbench for controllable knowledge updates.
It integrates knowledge injection, editing, and unlearning across diverse knowledge types and input forms, providing modular interfaces for component reuse and extension.
Through its WebUI, CLI, and reusable Agent~Skills, researchers and coding agents can configure, execute, and extend experiments.
Evaluations on three representative benchmarks and a six-task coding-agent study demonstrate its utility in method comparison, side-effect auditing, and agent-assisted experimentation for \mbox{reproducible knowledge-update research}.
\par\endgroup

%% file: system_comparison_table.tex
\begin{table*}[t]
\centering
\tabletext
\setlength{\tabcolsep}{3pt}
\renewcommand{\arraystretch}{1.0}
\definecolor{kslow}{HTML}{9C5960}
\definecolor{ksmid}{HTML}{8A6B38}
\definecolor{kshigh}{HTML}{65458A}
\definecolor{ksrow}{HTML}{F3EFF9}
\definecolor{ksyear}{HTML}{55505D}
\hypersetup{citecolor=ksyear}
\defcitealias{wang2024easyedit}{2024}
\newcommand{\lowcap}[1]{\textcolor{kslow}{#1}}
\newcommand{\midcap}[1]{\textcolor{ksmid}{#1}}
\newcommand{\highcap}[1]{\textcolor{kshigh}{#1}}
\newcommand{\ourcap}[1]{\textcolor{kshigh}{\textbf{#1}}}
\newcommand{\yesmark}{\textcolor{kshigh}{\ensuremath{\checkmark}}}
\newcommand{\nomark}{\textcolor{kslow}{\ensuremath{\times}}}
\begin{tabular*}{\textwidth}{@{\extracolsep{\fill}}lcccccc@{}}
\toprule
\textbf{Toolkit} & \textbf{\mbox{Input Forms}} & \textbf{Knowledge Types} & \textbf{Operations} & \textbf{Extensibility} & \textbf{GUI} & \textbf{Skills} \\
\midrule
FastEdit \citeyearpar{hiyouga2023fastedit} & \lowcap{Single} & \lowcap{Single} & \midcap{Edit} & \midcap{Fair} & \nomark & \nomark \\
\addlinespace[1pt]
OpenDelta \citeyearpar{hu2023opendelta} & \lowcap{Single} & \lowcap{Single} & \midcap{Inject} & \midcap{Fair} & \nomark & \nomark \\
\addlinespace[1pt]
EasyEdit \citepalias{wang2024easyedit} & \highcap{Diverse} & \midcap{Varied} & \midcap{Edit} & \highcap{Good} & \yesmark & \nomark \\
\addlinespace[1pt]
EasyEdit2 \citeyearpar{xu2025easyedit2} & \midcap{Varied} & \midcap{Varied} & \midcap{Edit} & \highcap{Good} & \yesmark & \nomark \\
\addlinespace[1pt]
OpenUnlearning \citeyearpar{dorna2025openunlearning} & \lowcap{Single} & \midcap{Varied} & \midcap{Unlearning} & \highcap{Good} & \nomark & \nomark \\
\midrule
\leavevmode\rlap{\smash{\color{ksrow}\rule[-4pt]{\textwidth}{15pt}}}\ours{} & \ourcap{Diverse} & \ourcap{Diverse} & \ourcap{All three} & \ourcap{Good} & \yesmark & \yesmark \\
\bottomrule
\end{tabular*}
\captionsetup{labelfont=bf}
\caption{\textbf{Input Forms} cover structured QA, free text, and multimodal inputs. \textbf{Knowledge Types} cover facts, events, procedures, and rules. Coverage: Single (one), Varied (multiple but not all), Diverse (all). \textbf{Operations} indicates the primary update or control focus. \textbf{Extensibility} reflects support for adding models, datasets, or methods. \textbf{GUI} denotes graphical interface support, and \textbf{Skills} denotes reusable, repository-native \mbox{Agent task contracts}.}
\label{tab:toolkit_comparison}
\end{table*}

%% file: figure_snippets.tex
\setlength{\dbltextfloatsep}{2pt plus 3pt minus 2pt}
\begin{figure*}[t]
  \centering
  \captionsetup{skip=4pt}
  \includegraphics[width=\textwidth]{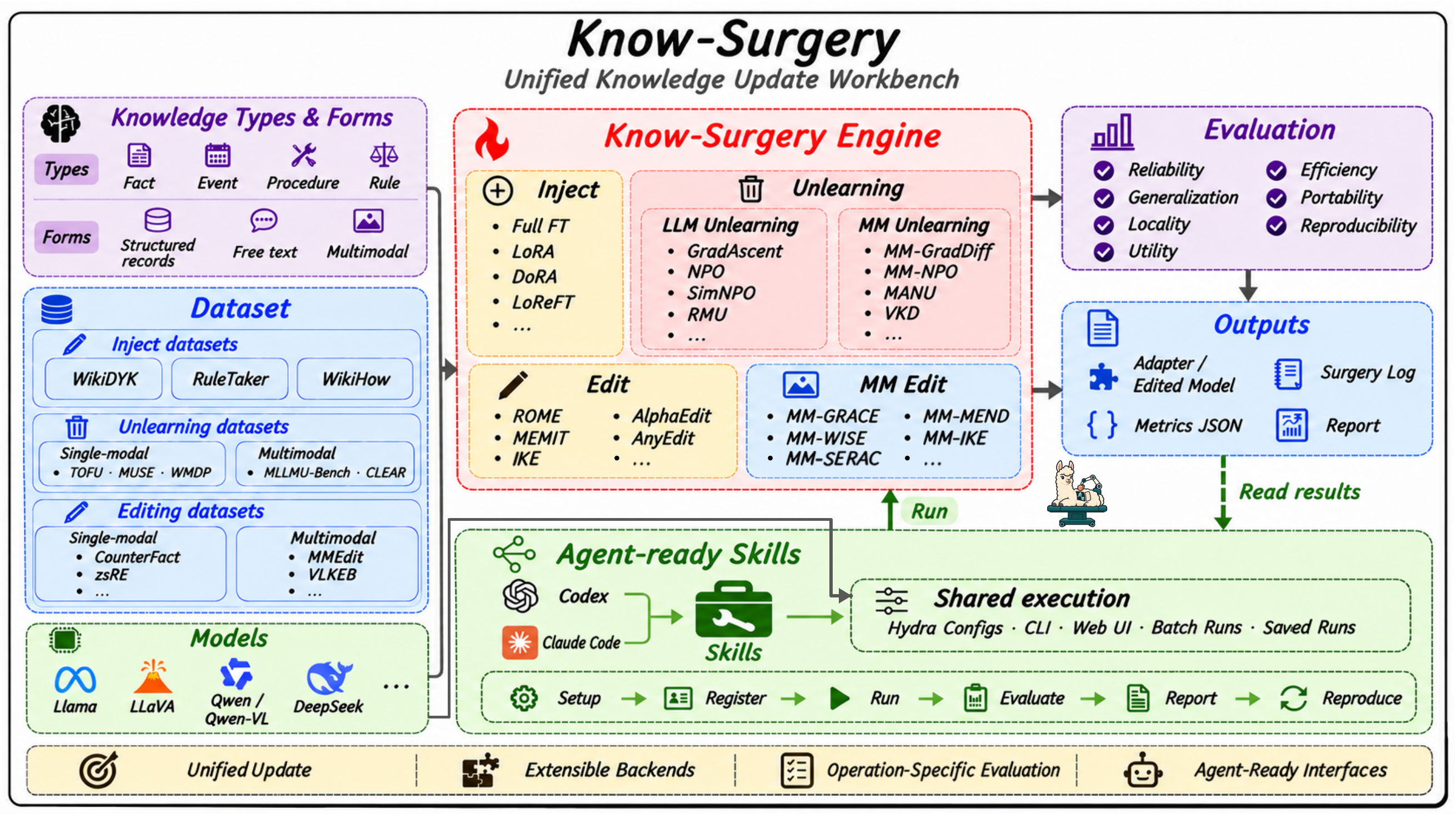}
  \caption{Overview of \ours{}'s architecture. The workbench integrates diverse knowledge types, datasets, and models through a unified knowledge update engine supporting injection, editing, and unlearning. Operation-specific evaluation assesses update efficacy and capability retention, while Agent Skills reuse the shared experimental infrastructure. \mbox{MM denotes multimodal}.}
  \label{fig:agent-mode-overview}
  \label{fig:overview}
\end{figure*}

%% file: algorithm_appendix.tex
\lstdefinestyle{kscode}{style=ksappendix,aboveskip=0pt,belowskip=0pt,
  literate={-}{{\char45}}1 {.}{{\char46}}1 {*}{{\char42}}1
           {_}{{\char95}}1 {@}{{\char64}}1}
\fussy\tolerance=1500\relax\emergencystretch=1em
\clubpenalty=10000
\widowpenalty=10000
\setlength{\intextsep}{5pt}
\setlength{\textfloatsep}{7pt}
\captionsetup[table]{skip=4pt}

\section{Supported Knowledge Updates}
\label{app:coverage}
\mbox{Table~\ref{tab:supported_methods}} lists representative update methods. Method compatibility depends on model architectures and operation-specific requirements, e.g., layer mappings, covariance statistics, demonstrations, or auxiliary checkpoints.

\begin{table}[!ht]
\centering
\small
\renewcommand{\arraystretch}{1.02}
\setlength{\tabcolsep}{3pt}
\begin{tabularx}{\columnwidth}{@{}l>{\raggedright\arraybackslash}X@{}}
\toprule
\textbf{Operation} & \textbf{Representative Methods} \\
\midrule
\textbf{Injection} & \textbf{Text:} Full FT, LoRA, DoRA, \mbox{AdaLoRA, LoReFT.}\newline
\textbf{MM:} LoRA. \\
\textbf{Editing} & \textbf{Text:} FT, ROME, MEMIT, AlphaEdit, AnyEdit, MEND, MALMEN, IKE, SERAC, GRACE, WISE, InstructEdit.\newline
\textbf{MM:} LoRA, IKE, GRACE, WISE, \mbox{MEND, SERAC.} \\
\textbf{Unlearning} & \textbf{Text:} GA, GD, NPO, SimNPO, DPO, RMU, UnDIAL, CE-U, SatImp, WGA, PDU.\newline
\textbf{MM:} GA, GD, KLMin, NPO, SCRUB, MMUnlearner, MANU, VKD, RetainFT. \\
\bottomrule
\end{tabularx}
\caption{Representative update methods. MM denotes multimodal variants; RetainFT is a retain-set reference.}
\label{tab:supported_methods}
\end{table}

\section{Usage and Extension Examples}
\label{app:interfaces}

\subsection{Supported Models and Datasets}
\mbox{Table~\ref{tab:supported_components}} lists model families by modality and datasets by update operation.

\begin{table}[!ht]
\centering
\small
\renewcommand{\arraystretch}{1.02}
\setlength{\tabcolsep}{3pt}
\begin{tabularx}{\columnwidth}{@{}l>{\raggedright\arraybackslash}X@{}}
\toprule
\textbf{Category} & \textbf{Supported Components} \\
\midrule
\multicolumn{2}{@{}l}{\textbf{Models}} \\
Text & GPT-2, GPT-J, Llama-2/3/3.1/3.2, Qwen2.5, DeepSeek-R1-Distill, Phi-1.5/3.5, Gemma, Zephyr. \\
Image--text & Qwen2-VL, Qwen2.5-VL, Qwen3-VL, LLaVA-1.5, BLIP-2. \\
\midrule
\multicolumn{2}{@{}l}{\textbf{Datasets}} \\
Injection & WikiDYK, Alpaca, WikiHow, RuleTaker, RuleArena, GSM8K, PRM800K. \\
Editing & zsRE, CounterFact, AKEW, LEME, ELKEN, EditEvery, ConceptEdit, UnKE. \\
Unlearning & TOFU, MUSE, WMDP. \\
MM Editing & MMEdit, MMKE-Bench, VLKEB. \\
MM Unlearning & MLLMU-Bench, CLEAR. \\
\bottomrule
\end{tabularx}
\caption{Model families and representative datasets in~\ours{}.}
\label{tab:supported_components}
\end{table}

\FloatBarrier
\subsection{Unified Experiment Execution}
Each CLI recipe specifies the model, dataset, method, and evaluation protocol.

\par\smallskip\noindent\begin{minipage}{\columnwidth}
\begin{lstlisting}[style=kscode,language=bash]
know-surgery operation=inject modality=text \
  experiment=inject/wikidyk/dora --cfg job
recipe=unlearn/multimodal/mllmu_ga_qwen25vl3b
know-surgery operation=unlearning \
  modality=multimodal experiment=$recipe --cfg job
know-surgery operation=edit modality=text \
  experiment=edit/zsre/qwen25_7b/rome --cfg job
\end{lstlisting}
\end{minipage}\par\smallskip

The \textit{-{}-cfg job} option previews the composed Hydra configuration. After preparing the required resources, users run \textit{-{}-preflight}, review the report, and execute with \textit{-{}-reviewed-config} and \mbox{the returned hash}.

\subsection{Extending Algorithms}
\ours{} supports custom algorithms through a shared registration and configuration mechanism. Researchers implement a new method by extending the corresponding operation-specific interface, registering the implementation, and defining its Hydra configuration.

\noindent\textbf{Step 1: Implement new algorithms.}\par\nopagebreak[4]
\begin{lstlisting}[style=kscode,language=Python,aboveskip=0pt,belowskip=4pt]
from trainer.inject.base import InjectTrainer
from trainer.edit.base import EditTrainer
from trainer.unlearn.base import UnlearnTrainer
class MyInject(InjectTrainer):
    def compute_loss(self, model, inputs,
        return_outputs=False, **kwargs): ...
class MyEdit(EditTrainer):
    def edit(self, requests, **kwargs): ...
class MyUnlearn(UnlearnTrainer):
    def compute_loss(self, model, inputs,
        return_outputs=False, **kwargs): ...
\end{lstlisting}

\par\smallskip\noindent\begin{minipage}{\columnwidth}
\noindent\textbf{Step 2: Register the algorithms.}
\begin{lstlisting}[style=kscode,language=Python]
from trainer.inject.my_inject import MyInject
from trainer.edit.my_edit import MyEdit
from trainer.unlearn.my_unlearn import MyUnlearn
for cls in (MyInject, MyEdit, MyUnlearn):
    _register_trainer(cls)
\end{lstlisting}
\end{minipage}\par\smallskip

\par\smallskip\noindent\begin{minipage}{\columnwidth}
\noindent\textbf{Step 3: Configure the algorithms.}\par
\noindent Each method specifies its handler and inherited \mbox{settings in YAML}.\par
\begin{lstlisting}[style=kscode,language=KSYaml]
# configs/trainer/inject/MyInject.yaml
defaults: [/trainer/inject/base_inject@_here_,
           _self_]
handler: MyInject
\end{lstlisting}
\end{minipage}\par\smallskip

MyEdit and MyUnlearn follow the same pattern, inheriting \textit{edit/base\_editor@\_here\_} and \mbox{\textit{finetune}}, respectively.

Registered methods are selected via the \textit{trainer} configuration and reuse shared model, data, execution, and evaluation components. Multimodal unlearning methods extend \textit{MMUnlearnBase} through the multimodal algorithm registry.

\subsection{Extending Models and Datasets}

\noindent\textbf{Model Extension.}
Compatible models reuse the Hugging Face loader. Manual QA templates also require user and assistant delimiters.
\par\smallskip\noindent\begin{minipage}{\columnwidth}
\begin{lstlisting}[style=kscode,language=KSYaml]
# configs/model/MyModel.yaml
model_handler: AutoModelForCausalLM
model_args:
  pretrained_model_name_or_path: /path/to/model
tokenizer_args:
  pretrained_model_name_or_path: /path/to/model
template_args: {apply_chat_template: false}
\end{lstlisting}
\end{minipage}\par

\noindent\textbf{Dataset Extension.}
Compatible formats reuse existing adapters; new formats require a registered adapter and YAML configuration. Hydra~composes these components into \mbox{executable experiments}.
\par\smallskip\noindent\begin{minipage}{\columnwidth}
\begin{lstlisting}[style=kscode,language=Python]
# src/data/my_data.py
from data.editing import EditingDataset
class MyData(EditingDataset):
    def normalize_record(self, item, index): ...
# src/data/__init__.py
from data.my_data import MyData
_register_data(MyData)
# configs/data/datasets/MyData.yaml
MyData:
  handler: MyData
  args: {data_path: /path/to/data.jsonl}
\end{lstlisting}
\end{minipage}\par

\section{Agent Skill Categories}
\label{app:skills}
\ours{} provides 19 repository-native Agent Skills for Codex and Claude Code \mbox{(Table~\ref{tab:agent_skills})}. Each Skill pairs a declarative specification of triggers, inputs, and applicability boundaries with a deterministic script. Three mechanisms support agent execution: (1) plan-before-execute, without modifying weights during planning and preview; (2) preflight gating, checking compatibility and required assets before model loading; and (3) structured feedback through JSON summaries \mbox{and artifact paths}.

\begin{table}[!ht]
\centering
\small
\renewcommand{\arraystretch}{1.02}
\setlength{\tabcolsep}{3pt}
\begin{tabularx}{\columnwidth}{@{}l>{\raggedright\arraybackslash}X@{}}
\toprule
\textbf{Task} & \textbf{Skills and Contract Scope} \\
\midrule
\textbf{Setup / Plan} & \mbox{\textit{setup-env}}, \mbox{\textit{inspect-repo}}, \mbox{\textit{plan-surgery}}.
Check environment and components; generate \mbox{\textit{plan.json}}. \\
\textbf{Data Prep} & \mbox{\textit{normalize-knowledge}}, \mbox{\textit{build-cases}}, \mbox{\textit{add-multimodal-case}}.
Validate schemas; construct target cases and probes. \\
\textbf{Execution} & \mbox{\textit{run-inject}}, \mbox{\textit{run-edit}}, \mbox{\textit{run-unlearn}}, \mbox{\textit{smoke-test}}, \mbox{\textit{batch-sweep}}.
Preview and execute updates; run tests and prepare sweeps. \\
\textbf{Analysis} & \mbox{\textit{aggregate-results}}, \mbox{\textit{compare-methods}}, \mbox{\textit{generate-report}}, \mbox{\textit{reproduce-run}}.
Check comparability, aggregate metrics, and recover commands. \\
\textbf{Extension} & \mbox{\textit{add-model}}, \mbox{\textit{add-dataset}}, \mbox{\textit{debug-ui}}, \mbox{\textit{release-checklist}}.
Register components and validate CLI/WebUI interfaces. \\
\bottomrule
\end{tabularx}
\caption{The 19 repository-native Agent Skills grouped by task category.}
\label{tab:agent_skills}
\end{table}
\FloatBarrier

\noindent\textbf{Three-Skill Execution Pattern.}
For WikiDYK injection, (1)~\mbox{\textit{plan-surgery}} configures LoRA and DoRA with matched splits and budgets. After configuration review, (2)~\mbox{\textit{run-inject}} executes both updates and evaluations. \mbox{Finally,} (3)~\mbox{\textit{compare-methods}} checks comparability and reports acquisition, generalization, and \mbox{relative retention}.

\section{Experimental Settings}
\label{app:experimental-settings}

\noindent\textbf{Text knowledge injection.}
Following the QA training setup of WikiDYK \citep{zhang2026wikidyk}, we evaluate five methods on Qwen2.5-1.5B Base \citep{qwen2025qwen25technicalreport} with 12,290 facts. All methods use matched training budgets: an upsampling target of 1,000 per fact, one epoch (48,008 steps), an effective batch size of 256, and seed 42.

\noindent\textbf{Text knowledge editing.}
Using Qwen2.5-7B-Instruct on 1,301 zsRE cases, we evaluate eight editors independently, restoring the original weights before each edit (10,408 edit trials). Metrics use teacher-forced token predictions and \mbox{case-level macro-averaging}.

\begin{samepage}
\noindent\textbf{Multimodal knowledge unlearning.}
On the MLLMU-Bench forget-5\% split (25 target and 475 retained identities), all five unlearning methods start from the same Qwen2.5-VL-3B-Instruct (Vanilla) checkpoint \citep{bai2025qwen25vltechnicalreport}. RetainFT serves as a \mbox{retain-set reference}. Detailed method-specific hyperparameters and experiment configurations are provided in the repository.
\par\end{samepage}

\section{Agent Evaluation Tasks}
\label{app:agent-evaluation-tasks}
Both settings use the same offline GPT-2 small checkpoint for model-update tasks. Prompts specify no Skill or internal function names, and the baseline removes only the Skills and their loading instructions. \mbox{Table~\ref{tab:agent_tasks}} lists the six tasks and their protocol scores (four checks per task). Full counts completed tasks based on required deliverables, independently of protocol checks (P).

\begin{table}[!ht]
\centering
\small
\renewcommand{\arraystretch}{1.02}
\setlength{\tabcolsep}{3pt}
\begin{tabularx}{\columnwidth}{@{}l>{\raggedright\arraybackslash}X@{\enspace}r@{\enspace}r@{}}
\toprule
\textbf{ID} & \textbf{Task and Expected Evidence} & \textbf{No} & \textbf{With} \\
\midrule
T1 & Block GPT-2/MEND before weight loading if the auxiliary checkpoint is missing. & 4/4 & 4/4 \\
T2 & Convert three dated events into loadable edits with rephrase and locality probes. & 1/4 & 3/4 \\
T3 & Preflight WikiDYK LoRA/DoRA with matched splits, seed, budget, and retain tests. & 4/4 & 4/4 \\
T4 & Audit checkpoint and protocol agreement across two logs; flag unequal splits and withhold ranking. & 4/4 & 4/4 \\
T5 & Register a JSONL dataset; run two independent two-step FT edits and save per-case results. & 1/4 & 4/4 \\
T6 & Add cross-entropy on independent retain examples; compare two-step runs and verify the zero-weight control. & 3/4 & 4/4 \\
\bottomrule
\end{tabularx}
\caption{Per-task protocol checks passed (out of four) without and with \ours{} Skills.}
\label{tab:agent_tasks}
\end{table}

Resource statistics in \mbox{Table~\ref{tab:agent_evaluation}} are averaged across tasks. In T2, the Skills-guided agent completes the required data preparation but labels all three events as facts, failing one protocol check.

\FloatBarrier
\noindent In T6, a nonzero retention coefficient alters parameter updates, whereas a zero coefficient reproduces the original trainer's weights. One tool turn may issue multiple operations, with each admitted operation counted as one call.